\documentclass[11pt,letterpaper]{article}
\usepackage[margin=1in,headheight=15pt,headsep=14pt,footskip=29pt]{geometry}
\usepackage[T1]{fontenc}
\usepackage{newtxtext}
\usepackage{amsmath,amsthm}
\usepackage{newtxmath}
\usepackage{microtype,booktabs,tikz,caption,fancyhdr,titlesec,placeins}
\usepackage[numbers,sort&compress]{natbib}
\usepackage{hyperref}
\definecolor{ink}{HTML}{17324D}
\definecolor{sea}{HTML}{037779}
\definecolor{rust}{HTML}{AD4A23}
\definecolor{muted}{HTML}{526475}
\definecolor{pale}{HTML}{DCE4E9}
\newcommand{\ba}{\mathrm{BA}}
\newcommand{\tr}{\mathrm{tr}}
\newcommand{\CiteLink}[2]{\href{#1}{#2}}
\newcommand{\paperTitle}{Weight-Space Programming for Cross-Species Aging Clocks}
\newcommand{\paperSubtitle}{Plato-Inspired Alignment and Pareto Trade-offs in Single-Cell Foundation Models}
\newcommand{\artifact}[2]{\href{https://github.com/hongqin/scgpt-aging-wsp/blob/948cfb62d9d90aae154ffc98edd326e65b349ed2/#1}{#2}}
\makeatletter\let\plaininput\@@input\makeatother
\hypersetup{colorlinks,linkcolor=sea,citecolor=sea,urlcolor=sea,
 pdftitle={\paperTitle. \paperSubtitle},
 pdfauthor={Mohammad Aman Ullah Al Amin and Hong Qin},
 pdfsubject={Cross-species age classification with scGPT and Geneformer},
 pdfkeywords={weight-space programming, paired alignment, Pareto trade-offs, single-cell aging}}
\title{\paperTitle\\\paperSubtitle}
\author{Mohammad Aman Ullah Al Amin \and Hong Qin}
\date{}
\titleformat{\section}{\sffamily\Large\bfseries\color{ink}}{\thesection}{.65em}{}
\titleformat{\subsection}{\sffamily\large\bfseries\color{ink}}{\thesubsection}{.6em}{}
\titleformat{\paragraph}[runin]{\bfseries\color{ink}}{}{0pt}{}
\titlespacing*{\section}{0pt}{2.3ex plus .5ex minus .3ex}{1.1ex}
\titlespacing*{\subsection}{0pt}{1.9ex plus .4ex minus .2ex}{.8ex}
\titlespacing*{\paragraph}{0pt}{1.4ex plus .4ex minus .2ex}{.55em}
\begin{document}
\thispagestyle{plain}
\noindent{\sffamily\small\color{sea}\textbf{PREPRINT}\hfill December 2026}\par
\vspace{.6em}
{\centering
{\fontsize{22}{25}\selectfont\bfseries\color{ink}Weight-Space Programming for\\Cross-Species Aging Clocks\par}
\vspace{.35em}
{\large\sffamily\color{ink}\paperSubtitle\par}
\vspace{1.05em}
{\large Mohammad Aman Ullah Al Amin\textsuperscript{1}\qquad Hong Qin\textsuperscript{1,2}\par}
\vspace{.35em}
{\small\textsuperscript{1}Department of Computer Science\qquad
\textsuperscript{2}School of Data Science\\
Old Dominion University, Norfolk, Virginia, USA\par}}
\vspace{.8em}
\begin{abstract}
When a human age classifier is adapted to another species, which human predictions should it retain? Restricting Geneformer to shared genes reduced human balanced accuracy from 90.70\% to 53.37\% before adaptation. We study weight-space programming in scGPT and Geneformer under simultaneous constraints on the native and shared human gene panels. Inspired by Plato's Key, we align paired representations of the same human cells and fold the resulting maps into model weights. We evaluate supervised edits by withholding whole animals or collection groups, using 58,236 cells and nuclei from 26 units across fly, mouse and worm. At the prespecified limit of 1.8 percentage points of loss on each human panel, aligning two age directions changed balanced accuracy by $+0.004$ to $+0.031$ points in scGPT and $-0.613$ to $-0.124$ points in Geneformer relative to centering and scaling. At zero permitted loss, Geneformer gained 1.149 to 11.845 points. A post hoc decomposition attributes most of these gains to folds where only age alignment produced an eligible edit. In a separate scGPT analysis, a human-anchored readout trailed ridge by less than two points overall yet lost recall in all nine middle-aged groups. These internal comparisons show why reporting edit eligibility and stage-specific errors changes the interpretation of an accuracy trade-off.

\end{abstract}
\section{Introduction}

An aging clock trained on human cells faces two changes when applied to a different species. Fewer genes are available in common, and the relationship between expression and age may change. The first effect can be studied without observing a single animal. On the same human cells, restricting scGPT to shared genes changed its balanced accuracy (BA) by only 0.29 percentage points. The corresponding change for Geneformer was 37.33 points. An edit that protects performance only on the restricted input could sacrifice much of the original human classifier's accuracy.

We ask how well a single decision rule can classify human and animal age stages while protecting both human measurements. We use \emph{weight-space programming} (WSP) \citep{wsp} to mean direct numerical changes to trained weights. Our programs use linear algebra and discrete search without backpropagation. We adapt the paired representation idea in \emph{Plato's Key} \citep{plato} to two views of each human cell within one model. A matched comparison with centering and scaling tests the value of aligning age directions. A finite Pareto analysis tracks animal fit, both human scores and the number of parameters changed.

The central distinction is between finding a change that satisfies both human constraints and making better predictions when either method can change the model. In Geneformer, the advantage observed under strict retention disappeared by the next tested tolerance of half a point. A complementary study of scGPT asks what a small average difference hides about the middle age group. Both studies use the same animal cohorts. Our endpoint is the recorded age stage of the animal or collection that supplied a cell.

\section{Cohorts and evaluation}
\label{sec:data}

\begin{table}[htbp]
\centering\small
\caption{Age windows and evaluation units. Counts within each row follow young, middle and old order. The two human rows overlap. The animal cohorts are shared across studies.}
\label{tab:cohorts}
\begin{tabular}{@{}llrrr@{}}
\toprule
Cohort & Recorded ages & Units & Cells or nuclei & Folds\\
\midrule
Human, two models & 19--22 / 41--42 / 62--75 y & 66 donors & 3,199 & ---\\
Human, scGPT readout & 19--22 / 41--42 / 62--75 y & 18 / 20 / 39 & 3,649 & ---\\
Fly & 5 / 30 / 70 d & 3 / 2 / 2 & 27,547 & 12\\
Mouse & 1 / 18 / 30 mo & 2 / 4 / 4 & 14,764 & 32\\
Worm & 1 / 6 / 14 d & 3 / 3 / 3 & 15,925 & 27\\
\bottomrule
\end{tabular}
\end{table}

\paragraph{Age definitions.}
Following work on shared transcriptional signatures of aging \citep{aman}, we studied human cells from the Asian Immune Diversity Atlas \citep{aida}, fly nuclei from the Fly Cell Atlas and Aging Fly Cell Atlas \citep{fca,afca}, mouse droplet data from Tabula Muris Senis \citep{tms} and wild-type N2 worm collections from GSE229022 \citep{gao}. We ranked units within each reference cohort, using midpoint ranks for ties. Eligibility required agreement between the original age label and the corresponding percentile window of 0--20, 30--70 or 80--100. This cohort definition used age metadata before partitioning. The gaps exclude intermediate ages near the boundaries. The windows in Table~\ref{tab:cohorts} describe ranks within each sample and do not establish equivalent fractions of lifespan.

\paragraph{Units and folds.}
Cells from the same animal share biology and experimental conditions \citep{zimmerman}. We kept all tissues of each mouse together. Fly units combine head and body within a collection and sex group. Worm units are whole collections. Only the mice have individual animal identifiers. In each species we enumerated every combination that withholds one complete unit per stage. For example, two young, four middle-aged and four old mice yield $2\times4\times4=32$ folds. The 71 folds overlap extensively.

\paragraph{Three information settings.}
In design A we fit a species-specific classifier on all labeled animal development units and measure its in-sample accuracy. In B we restart from the human checkpoint, fit and select using human data alone and freeze one classifier per model and method for all recipients. In C we rebuild the supervised fit for every fold. Each held unit is excluded from its own fitting statistics, proposal generation, penalty selection and stopping rules. We locked all 142 model--fold panels before separate scoring. C measures internal generalization within previously studied cohorts. A and B ask different questions and serve as context.

\paragraph{Unit-weighted accuracy.}
For method $m$ and unit $u$ in stage $a$, let $r_{mu}$ be its fraction of correctly classified cells averaged over all fits that withheld it. Write $U_a$ for the units in this stage and $n_a=|U_a|$. With recalls expressed in percent,
\begin{equation}
\ba_m=\frac{1}{3}\sum_{a=1}^3\frac{1}{n_a}\sum_{u\in U_a}r_{mu}.
\label{eq:ba}
\end{equation}
Each stage receives equal weight, as does each unit within a stage. Human BA uses donors as units. We report the mean human BA over the selected fits. The same human observations guide selection and measure compliance with the constraints.

\section{Plato-inspired alignment and Pareto trade-offs}
\label{sec:alignment}

\paragraph{Two human views of each cell.}
For scGPT \citep{cui} and Geneformer \citep{geneformer}, we paired the same 3,199 human cells from 66 donors under two input panels. We excluded 11 of the earlier 77 donors because of overlap with a historical Geneformer test partition. The native human inputs contained 2,316 genes for scGPT and 17,266 usable genes before ranking for Geneformer. Both models also received a panel restricted to 2,295 shared orthologs. Native and shared human BA were 72.60\% and 72.31\% for scGPT, and 90.70\% and 53.37\% for Geneformer. The different sizes of the input changes confound a comparison of architectures. For scGPT we masked the 21 unavailable genes after binning, so they could still influence the bin edges.

\paragraph{Writing a paired map into weights.}
Plato's Key aligns representations across language models \citep{plato}. Here the two measurements come from different gene panels within a single checkpoint. Given a shared row feature $x$, donor-balanced human means $\mu_s,\mu_n$ and the ratio $s$ of native to shared centered root mean square norms, let
\[
  g_T(x)=(x-\mu_s)sT+\mu_n .
\]
For centered paired rows $X_s,X_n$ and diagonal donor weights $M$, write $X_s^\top M X_n=U\Sigma V^\top$. The orthogonal Procrustes solution $T=UV^\top$ allows reflections and uses no age labels. The control uses $T=I$ with the same means and scale. For the linear map $xW^\top+b^\top$, substituting $g_T(x)$ for $x$ gives the exact replacement
\[
 W'=sWT^\top,\qquad b'=b+W\mu_n^\top-W'\mu_s^\top .
\]
At the output, the transformed scores define a reference for the shared human panel. The native reference remains the original model's scores. The eventual classifier uses one set of weights for all three inputs, human native, human shared and the target species.

\paragraph{Two age directions.}
For a supervised alternative, form $D_s,D_n$ with rows equal to the normalized middle-minus-young and old-minus-middle human feature differences in each panel. We first average within donor and then equally across donors within age. For full row rank $D_s$, set
\begin{equation}
 T=I+D_s^\top(D_sD_s^\top)^{-1}(D_n-D_s).
 \label{eq:age}
\end{equation}
Then $D_sT=D_n$ before the global scaling. Among all such maps, this choice minimizes $\|T-I\|_F$. The columns of $T-I$ lie in the row space of $D_s$, whereas those of any feasible additional change lie in its null space. The two corrections are orthogonal in the Frobenius inner product. The map itself may change angles.

\paragraph{Depth and controls.}
We tested the output alone, then added the hidden classifier projections, then both feedforward projections of Transformer block 12. The hidden projections are two linear layers in scGPT and the pooler before the hyperbolic tangent in Geneformer. Upstream edits applied one quarter of each folded change. Attention and blocks 1--11 remained frozen. All maps used original human features. At each depth, the control matched the age method in centering, scaling, layers, step sizes and proposal budget. Five additional controls shuffled native donor ages using the same permutation across layers.

\paragraph{Feasibility and selection.}
Let $A(\theta)$ denote animal fitting BA in a supervised search, $H_s,H_n$ the two human BA values and $k$ the number of parameters changed from the source $\theta_0$. For a finite candidate set $\mathcal C$, a vector $(A,H_s,H_n,-k)$ is dominated if another candidate matches or exceeds all four entries and improves at least one. At a common tolerance $L$ in percentage points, the best attainable fitting score is
\begin{equation}
 F(L)=\max_{\theta\in\mathcal C\cup\{\theta_0\}}
 \big\{A(\theta)\mid H_j(\theta)\ge H_j(\theta_0)-L,\ j\in\{s,n\}\big\}.
 \label{eq:frontier}
\end{equation}
The feasible sets are nested, so $F(L)$ cannot decrease as $L$ grows. The same reasoning gives no monotonicity guarantee for held scores. We break ties by the better worst signed human change, fewer changed parameters and earlier proposal order. This rule selects one operating point per limit. It need not enumerate every Pareto-optimal solution. In design B the fitting objective is shared human BA.

For each method we solved weighted least-squares problems for changes to the output weights and bias, penalizing deviations from both human references and the size of the change. Two target scales, two regularization strengths, two step fractions and three strengths for each human penalty gave 72 proposals (Appendix~\ref{app:implementation}). Selecting the original model restores the entire checkpoint, including upstream layers. We call this a fallback. An unrestricted ridge classifier on the original features provides a benchmark without the human constraints.

\section{When does alignment help?}
\label{sec:pareto}

\begin{table}[htbp]
\centering\small
\caption{Animal BA (\%) for deep age alignment at $L=1.8$. A evaluates the same animals used for supervised fitting. B selects on humans alone. C shows fitting and held BA within the same cross-validation protocol. The last two columns compare held middle-stage recall in C (\%).}
\label{tab:designs}
\begin{tabular}{@{}llrrrrrr@{}}
\toprule
& & A & B & \multicolumn{2}{c}{C, animal BA} & \multicolumn{2}{c}{C, middle recall}\\
\cmidrule(lr){5-6}\cmidrule(l){7-8}
Model & Species & Full fit & Human only & Fit & Held & Age edit & Ridge\\
\midrule
\plaininput tables/designs.tex
\bottomrule
\end{tabular}
\end{table}

\paragraph{How much do labels matter?}
The same family of edits gives very different results across information settings (Table~\ref{tab:designs}). Full-cohort fitting reached 62.43--73.78\% BA. Human-only selection produced 29.79--35.02\%, close to the one-third reference for predictions independent of stage. Design C used fewer fitting units than A. Its own fitting and held columns give the relevant comparison for overfitting. For example, Geneformer mouse scored 68.06\% on fitting units and 47.36\% on held mice.

\begin{table}[htbp]
\centering\small\setlength{\tabcolsep}{4.1pt}
\caption{Withheld-unit BA (\%) at the primary 1.8-point limit. The first three edits affect the output alone. The deep pair includes the classifier and block 12. Scale denotes centering and scaling. $\Delta$ is deep age minus deep scale in percentage points before rounding. The last two columns give human development BA for the deep age edit.}
\label{tab:dual}
\begin{tabular}{@{}llr rrr rrr rr@{}}
\toprule
& & &\multicolumn{3}{c}{Output editing} &\multicolumn{3}{c}{Through block 12} &\multicolumn{2}{c}{Human BA}\\
\cmidrule(lr){4-6}\cmidrule(lr){7-9}\cmidrule(l){10-11}
Model & Species & Ridge & Unaligned & Scale & Procrustes & Scale & Age & $\Delta$ & Shared & Native\\
\midrule
\plaininput tables/dual.tex
\bottomrule
\end{tabular}
\end{table}

\paragraph{The primary comparison.}
We prespecified the deep age map versus centering and scaling at the same depth in C. At $L=1.8$ both methods selected an edit in every fold. All three scGPT differences were positive and below 0.032 points. All three Geneformer differences were negative (Table~\ref{tab:dual}). Omitting one held unit at a time from the aggregate could reverse the scGPT mouse contrast. The three Geneformer contrasts remained negative. These checks hold the fitted models fixed.

The Geneformer edits illustrate a trade-off even within humans. Relative to scaling, alignment gained 3.78--4.37 points on the shared human panel. For the mouse fit, shared human BA rose from 56.90\% to 61.26\% while native human BA fell from 90.13\% to 89.92\%. In the same comparison mouse middle-stage recall fell from 41.05\% to 40.31\%. Improved performance on one human input view gave little indication of what happened in mice.

\paragraph{How much did the extra parameters buy?}
Deep age alignment changed 1,052,110 scGPT and 5,315,331 Geneformer parameters, including biases. Output-only editing changed 1,539 and 2,307, respectively. Deeper editing gave no consistent benefit. In Geneformer worm, for instance, the unaligned output edit reached 66.30\% BA while deep alignment reached 64.58\%. In all six panels the output-only Procrustes reference trailed its scale control before rounding. In an earlier in-sample search with 216 dense proposals per reference, Geneformer mouse BA rose from 63.73\% without alignment to 65.16\% with Procrustes, but scaling alone reached 65.20\%. That exploratory result motivated the matched control.

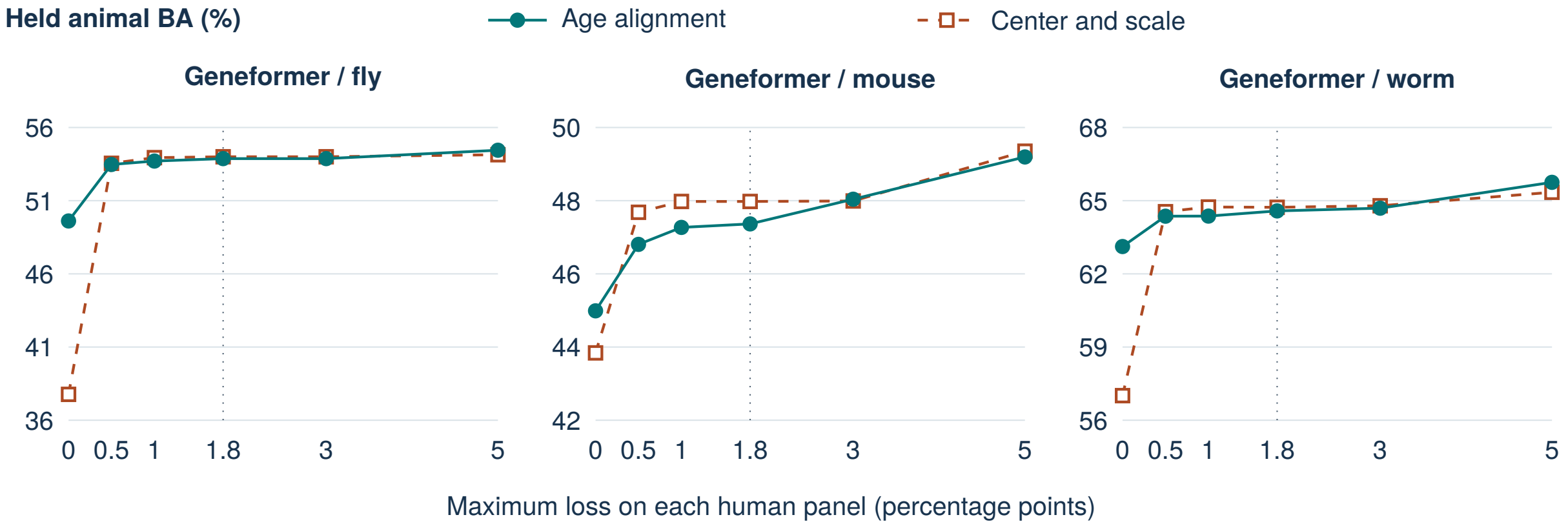
\begin{figure}[htbp]
\centering
\begin{tikzpicture}[x=1mm,y=1mm,every node/.style={font=\sffamily\scriptsize,text=ink,inner sep=0.45mm}]
\node[anchor=west] at (0,41) {\textbf{Held animal BA (\%)}};
\draw[sea,thick] (50,41) -- (56,41); \fill[sea] (53,41) circle (.78);
\node[anchor=west] at (57,41) {Age alignment};
\draw[rust,dashed,thick] (94,41) -- (100,41);
\draw[rust,fill=white,thick] (96.35,40.35) rectangle (97.65,41.65);
\node[anchor=west] at (101,41) {Center and scale};
\node at (79,-9) {Maximum loss on each human panel (percentage points)};
\node at (29,35) {\textbf{Geneformer / fly}};
\draw[pale] (7,0.0) -- (51,0.0);
\node[anchor=east] at (6,0.0) {36};
\draw[pale] (7,7.5) -- (51,7.5);
\node[anchor=east] at (6,7.5) {41};
\draw[pale] (7,15.0) -- (51,15.0);
\node[anchor=east] at (6,15.0) {46};
\draw[pale] (7,22.5) -- (51,22.5);
\node[anchor=east] at (6,22.5) {51};
\draw[pale] (7,30.0) -- (51,30.0);
\node[anchor=east] at (6,30.0) {56};
\node at (7.0,-3) {0};
\node at (11.4,-3) {0.5};
\node at (15.8,-3) {1};
\node at (22.840000000000003,-3) {1.8};
\node at (33.400000000000006,-3) {3};
\node at (51.0,-3) {5};
\draw[muted,dotted] (22.840000000000003,0) -- (22.840000000000003,30);
\draw[rust,dashed,thick] (7.00,2.65) -- (11.40,26.33) -- (15.80,26.91) -- (22.84,27.00) -- (33.40,27.00) -- (51.00,27.21);
\draw[rust,thick,fill=white] (7.00,2.65) ++(-.65,-.65) rectangle ++(1.3,1.3);
\draw[rust,thick,fill=white] (11.40,26.33) ++(-.65,-.65) rectangle ++(1.3,1.3);
\draw[rust,thick,fill=white] (15.80,26.91) ++(-.65,-.65) rectangle ++(1.3,1.3);
\draw[rust,thick,fill=white] (22.84,27.00) ++(-.65,-.65) rectangle ++(1.3,1.3);
\draw[rust,thick,fill=white] (33.40,27.00) ++(-.65,-.65) rectangle ++(1.3,1.3);
\draw[rust,thick,fill=white] (51.00,27.21) ++(-.65,-.65) rectangle ++(1.3,1.3);
\draw[sea,thick] (7.00,20.42) -- (11.40,26.21) -- (15.80,26.56) -- (22.84,26.81) -- (33.40,26.81) -- (51.00,27.67);
\fill[sea] (7.00,20.42) circle (.78);
\fill[sea] (11.40,26.21) circle (.78);
\fill[sea] (15.80,26.56) circle (.78);
\fill[sea] (22.84,26.81) circle (.78);
\fill[sea] (33.40,26.81) circle (.78);
\fill[sea] (51.00,27.67) circle (.78);
\node at (83,35) {\textbf{Geneformer / mouse}};
\draw[pale] (61,0.0) -- (105,0.0);
\node[anchor=east] at (60,0.0) {42};
\draw[pale] (61,7.5) -- (105,7.5);
\node[anchor=east] at (60,7.5) {44};
\draw[pale] (61,15.0) -- (105,15.0);
\node[anchor=east] at (60,15.0) {46};
\draw[pale] (61,22.5) -- (105,22.5);
\node[anchor=east] at (60,22.5) {48};
\draw[pale] (61,30.0) -- (105,30.0);
\node[anchor=east] at (60,30.0) {50};
\node at (61.0,-3) {0};
\node at (65.4,-3) {0.5};
\node at (69.8,-3) {1};
\node at (76.84,-3) {1.8};
\node at (87.4,-3) {3};
\node at (105.0,-3) {5};
\draw[muted,dotted] (76.84,0) -- (76.84,30);
\draw[rust,dashed,thick] (61.00,6.90) -- (65.40,21.31) -- (69.80,22.42) -- (76.84,22.42) -- (87.40,22.47) -- (105.00,27.57);
\draw[rust,thick,fill=white] (61.00,6.90) ++(-.65,-.65) rectangle ++(1.3,1.3);
\draw[rust,thick,fill=white] (65.40,21.31) ++(-.65,-.65) rectangle ++(1.3,1.3);
\draw[rust,thick,fill=white] (69.80,22.42) ++(-.65,-.65) rectangle ++(1.3,1.3);
\draw[rust,thick,fill=white] (76.84,22.42) ++(-.65,-.65) rectangle ++(1.3,1.3);
\draw[rust,thick,fill=white] (87.40,22.47) ++(-.65,-.65) rectangle ++(1.3,1.3);
\draw[rust,thick,fill=white] (105.00,27.57) ++(-.65,-.65) rectangle ++(1.3,1.3);
\draw[sea,thick] (61.00,11.21) -- (65.40,18.02) -- (69.80,19.76) -- (76.84,20.12) -- (87.40,22.65) -- (105.00,26.98);
\fill[sea] (61.00,11.21) circle (.78);
\fill[sea] (65.40,18.02) circle (.78);
\fill[sea] (69.80,19.76) circle (.78);
\fill[sea] (76.84,20.12) circle (.78);
\fill[sea] (87.40,22.65) circle (.78);
\fill[sea] (105.00,26.98) circle (.78);
\node at (137,35) {\textbf{Geneformer / worm}};
\draw[pale] (115,0.0) -- (159,0.0);
\node[anchor=east] at (114,0.0) {56};
\draw[pale] (115,7.5) -- (159,7.5);
\node[anchor=east] at (114,7.5) {59};
\draw[pale] (115,15.0) -- (159,15.0);
\node[anchor=east] at (114,15.0) {62};
\draw[pale] (115,22.5) -- (159,22.5);
\node[anchor=east] at (114,22.5) {65};
\draw[pale] (115,30.0) -- (159,30.0);
\node[anchor=east] at (114,30.0) {68};
\node at (115.0,-3) {0};
\node at (119.4,-3) {0.5};
\node at (123.8,-3) {1};
\node at (130.84,-3) {1.8};
\node at (141.4,-3) {3};
\node at (159.0,-3) {5};
\draw[muted,dotted] (130.84,0) -- (130.84,30);
\draw[rust,dashed,thick] (115.00,2.52) -- (119.40,21.37) -- (123.80,21.85) -- (130.84,21.82) -- (141.40,21.98) -- (159.00,23.36);
\draw[rust,thick,fill=white] (115.00,2.52) ++(-.65,-.65) rectangle ++(1.3,1.3);
\draw[rust,thick,fill=white] (119.40,21.37) ++(-.65,-.65) rectangle ++(1.3,1.3);
\draw[rust,thick,fill=white] (123.80,21.85) ++(-.65,-.65) rectangle ++(1.3,1.3);
\draw[rust,thick,fill=white] (130.84,21.82) ++(-.65,-.65) rectangle ++(1.3,1.3);
\draw[rust,thick,fill=white] (141.40,21.98) ++(-.65,-.65) rectangle ++(1.3,1.3);
\draw[rust,thick,fill=white] (159.00,23.36) ++(-.65,-.65) rectangle ++(1.3,1.3);
\draw[sea,thick] (115.00,17.80) -- (119.40,20.91) -- (123.80,20.92) -- (130.84,21.45) -- (141.40,21.73) -- (159.00,24.38);
\fill[sea] (115.00,17.80) circle (.78);
\fill[sea] (119.40,20.91) circle (.78);
\fill[sea] (123.80,20.92) circle (.78);
\fill[sea] (130.84,21.45) circle (.78);
\fill[sea] (141.40,21.73) circle (.78);
\fill[sea] (159.00,24.38) circle (.78);
\end{tikzpicture}
\caption{Geneformer accuracy after selection at six human loss limits. The advantage of age alignment at zero loss disappears by the next tested limit of 0.5 points. Dotted lines mark the primary 1.8-point limit. Lines join discrete observations. The vertical scales differ across species.}
\label{fig:retention-limits}
\end{figure}

\begin{table}[htbp]
\centering\small
\caption{Deep age alignment minus matched scaling on held animal BA, in percentage points. Columns give the maximum loss allowed independently on each human panel. The bold heading marks the primary limit.}
\label{tab:caps}
\begin{tabular}{@{}llrrrrrr@{}}
\toprule
Model & Species & 0 & 0.5 & 1 & \textbf{1.8} & 3 & 5\\
\midrule
\plaininput tables/caps.tex
\bottomrule
\end{tabular}
\end{table}

\paragraph{Strict retention changes the comparison.}
The deep age edit improved animal BA in 17 of 36 model, species and tolerance combinations (Table~\ref{tab:caps}). This misses the prespecified criterion of improvement in all six primary comparisons with no losses elsewhere. Yet at zero permitted loss it gained in every Geneformer panel (Figure~\ref{fig:retention-limits}). Zero loss here refers to aggregate BA on each human panel. Individual human predictions may still change.

\paragraph{A post hoc decomposition.}
For each species let $d_f$ be the difference in held BA between the age and scale policies in fold $f$. Partition the $N$ folds according to whether both methods, age alone, scale alone or neither had any eligible edited candidate. The contribution of a group $G$ to the total contrast is
\begin{equation}
 D_G=\frac{1}{N}\sum_{f\in G}d_f,\qquad
 \ba_{\rm age}-\ba_{\rm scale}=\sum_G D_G .
 \label{eq:contribution}
\end{equation}
Each held unit occurs equally often within its stage in this complete design, so averaging fold BA reproduces Eq.~\eqref{eq:ba}. This identity does not require independent folds. For the zero-loss Geneformer comparisons we verified that a method selected an edit whenever any edited candidate qualified.

\begin{table}[htbp]
\centering\small
\caption{Geneformer at zero permitted human loss. Fallback counts show how often each method kept the source. The two contributions use \emph{all} folds as the denominator. No fold admitted only a scale edit. When neither method could edit, both returned the same source.}
\label{tab:fallback}
\begin{tabular}{@{}lrrrrrrr@{}}
\toprule
&\multicolumn{2}{c}{Held BA (\%)}&\multicolumn{2}{c}{Fallbacks}&\multicolumn{3}{c}{Contribution (points)}\\
\cmidrule(lr){2-3}\cmidrule(lr){4-5}\cmidrule(l){6-8}
Species & Scale & Age & Scale & Age & Both eligible & Only age & Total\\
\midrule
\plaininput tables/fallback.tex
\bottomrule
\end{tabular}
\end{table}

In fly, only three folds admitted edits from both methods. Seven admitted an age edit alone and two admitted neither. The seven accounted for 11.571 of the 11.845 points gained (Table~\ref{tab:fallback}). Mouse and worm show the same concentration of the gain. Eligibility depends on the grid and human observations. The subset where both can edit is selected by the two procedures and cannot identify a causal effect of alignment.

\paragraph{What the shuffled controls measure.}
At $L=1.8$ the age method beat each of the five deep shuffled controls in all six panels. All $5\times71=355$ shuffled Geneformer fits reverted to the original checkpoint because every edited candidate violated at least one human constraint. This comparison therefore measures the consequences of disrupting donor-age correspondence under the constraints. The matched scale control provides the clearer test of directional alignment.
\FloatBarrier

\section{Which age groups bear the cost of a shared readout?}

Ridge had higher middle-stage recall than the deep age edit in all six panels (Table~\ref{tab:designs}). To examine individual units we turn to a separate scGPT study on the same animals. It used 3,649 cells from 77 human donors and a single human safeguard. The study kept all 2,316 scGPT genes and edited only the final classifier. Because the source panels and search rules differ, subtracting scores across studies would not isolate the effect of alignment.

\paragraph{Comparable inputs.}
The one-to-one ortholog map retained 2,316 genes in the model vocabulary. Human, fly and mouse counts were normalized to 10,000 per cell and transformed with log1p. Worm used stored counts. Within each cell the tokenizer assigned nonzero expression to 50 quantile bins and reserved a category for zero. The distinction between within-cell ranking and gene-specific scaling was consequential. For mouse, substituting the gene-scaled layer for normalized counts would have changed 7,586,306 of 7,869,780 token bins. We used the corrected input throughout this comparison.

All twelve Transformer blocks and both hidden classifier layers remained frozen. We encoded one unit at a time and verified two identical forward passes. Every method received the same 512 features per cell. Appendix~\ref{app:unit} gives the input checks.

\subsection{Three readouts on identical features}
\label{sec:methods}
Let $X$ contain the animal fitting features and $Y$ the three one-hot label columns. For a unit of size $N_u$ among $n_a^{\rm fit}$ fitting units at its stage, each cell has diagonal weight $M_{ii}=1/(3 n_a^{\rm fit}N_u)$. Define $\|A\|_M^2=\tr(A^\top M A)$. Let $H,M_H$ denote the human features and analogous weights. The source readout has weights $W_0$ and bias $c_0$.

\paragraph{Animal-specific ridge.}
We fit $W$ with a free intercept $c$ by minimizing
\[
  \|XW^\top+\mathbf{1}c^\top-Y\|_M^2 + \lambda\|W\|_F^2.
\]
Weighted centering removes the intercept from the solve. We select among eight penalties by animal fitting BA, preferring stronger shrinkage on ties. The human panel plays no role in selection. Scoring this readout on humans models the consequence of replacing the source classifier everywhere.

\paragraph{Human-anchored editing.}
Let $P=I_3-\mathbf{1}\mathbf{1}^\top/3$ and $Z_0=XW_0^\top+\mathbf{1}c_0^\top$. We specify a desired correction $R=qYP-sZ_0P+\mathbf{1}b^\top$ using label scale $q$, subtraction strength $s$ and a centered offset $b$. The bias stays fixed at $c_0$. The dense edit minimizes
\begin{equation}
\|X\Delta^\top-R\|_M^2+\beta\|H\Delta^\top\|_{M_H}^2+\lambda\|\Delta\|_F^2 .
\label{eq:obj}
\end{equation}
We solve a positive definite linear system to obtain
\begin{equation}
\Delta=R^\top MX(X^\top MX+\beta H^\top M_HH+\lambda I)^{-1}.
\label{eq:edit}
\end{equation}
The new coefficients are $W_0+\Delta$. This is supervised fitting without gradient descent. For $s=1$ the edit fits centered class targets with a penalty for moving away from the human model and changing its scores. For smaller $s$ the desired scores retain some original target logits. Even a small score change can flip a close human decision, motivating the separate accuracy safeguard (Appendix~\ref{app:penalty}).

\paragraph{Sparse weight-space editing.}
Starting at $W_0,c_0$, we try signed changes to one weight, then single or paired changes within an output row. Given fitting feature means $\mu_i,\mu_j$, changes $t,-t\mu_i/\mu_j$ cancel the mean logit shift before rounding. The sparse search permits up to 384 changed entries. A secondary refinement applies up to 48 rounds of sparse steps to a dense solution. It remains a dense edit.

\paragraph{Comparability.}
Both edit strategies require a strict increase in animal fitting BA, stage safeguards and a human BA within 1.8 points of the source score of 70.833\%. The methods differ in intercept freedom, candidate budgets and penalty grids. A difference in performance cannot be attributed to the human penalty alone. Appendix~\ref{app:unit} details the grids and ordered replay checks. We report both primary contrasts, anchored minus ridge and anchored minus sparse, for all species.

\paragraph{Relation to prior methods.}
The dense edit combines regularization toward starting weights \citep{l2sp} with preservation of earlier outputs \citep{lwf,uce}. Our question concerns the cost of sharing a classifier on a fixed representation. Methods such as SATURN learn cross-species feature alignment \citep{saturn}. Simpler features can outperform pretrained embeddings in some tasks \citep{zero}. Our comparison cannot establish a benefit from pretraining.

\subsection{Overall accuracy and stage-specific errors}
\label{sec:results}

\begin{table}[htbp]
\centering\small
\caption{Changes in held recall from ridge to anchored editing, in percentage points. The final columns span individual middle-aged units. Every middle-aged unit favors ridge.}
\label{tab:stages}
\begin{tabular}{@{}lrrrrr@{}}
\toprule
& \multicolumn{3}{c}{Mean by stage} & \multicolumn{2}{c}{Middle units}\\
\cmidrule(lr){2-4}\cmidrule(l){5-6}
Species & Young & Middle & Old & Min & Max \\
\midrule
\plaininput tables/stages.tex
\bottomrule
\end{tabular}
\end{table}

\begin{figure}[htbp]
\centering
\input{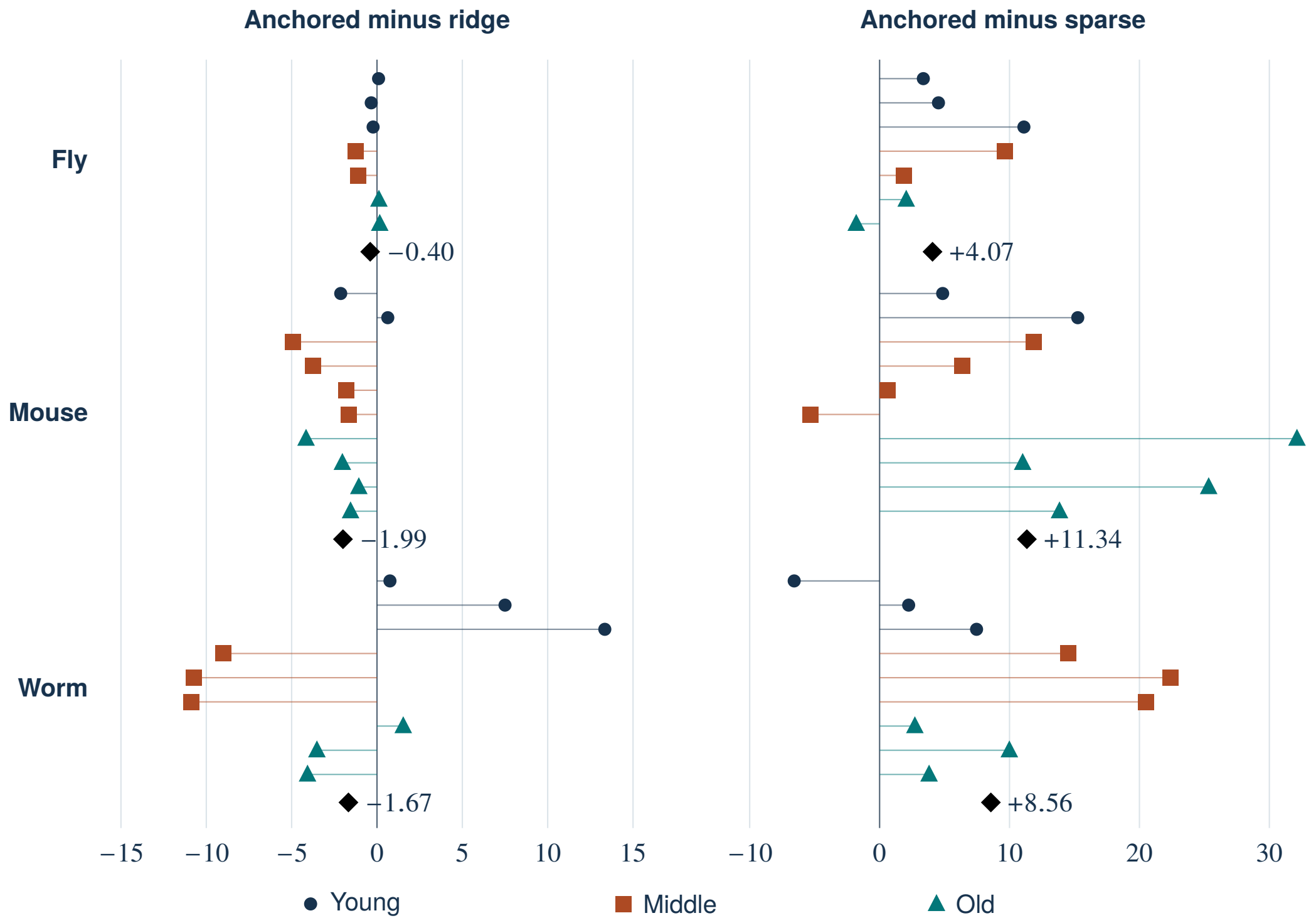}
\caption{Separate scGPT readout study. How the human-anchored edit changes recall relative to ridge and sparse editing. Each mark is one withheld unit averaged over its appearances. Diamonds show the equal-stage balanced accuracy difference in percentage points. Positive values favor anchoring. The two horizontal scales differ.}
\label{fig:units}
\end{figure}

\paragraph{Every middle-aged group loses recall.}
Ridge has the highest held animal BA in all three species. Anchored editing trails by 0.40, 1.99 and 1.67 percentage points in fly, mouse and worm. The corresponding deficits in middle-stage recall are 1.17, 3.03 and 10.20 points. Figure~\ref{fig:units} shows the individual contrasts. Both fly groups, all four mice and all three worm collections at middle age favor ridge. They share fitting samples across folds, so the nine signs describe the data and cannot be treated as independent trials.

The pattern outside middle age varies (Table~\ref{tab:stages}). In mouse the anchored readout loses recall on average at all three stages. In worm, better recognition of day 1 partly offsets poorer recognition of days 6 and 14. Even the smallest middle-stage loss exceeds 8.98 points. An overall difference below two points therefore gives little assurance that the classifiers identify the same stages equally well.

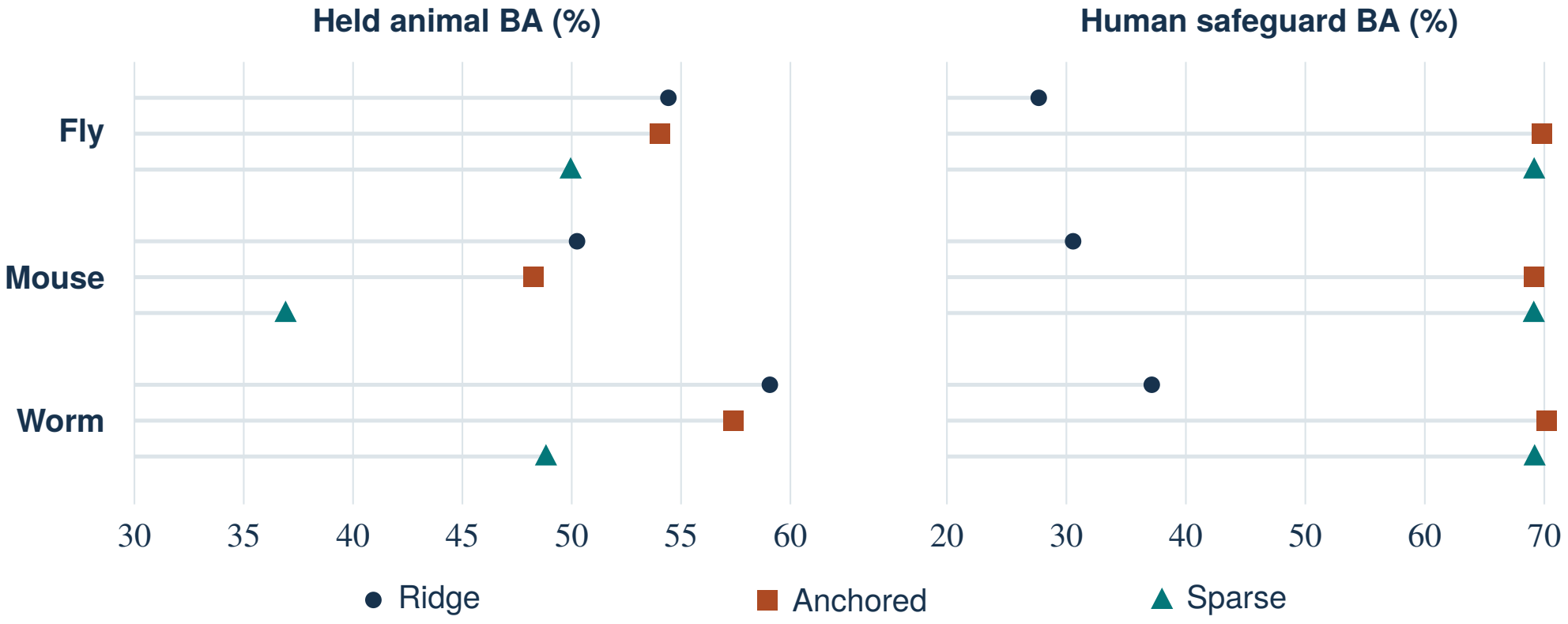
\begin{figure}[htbp]
\centering
\begin{tikzpicture}[x=1mm,y=1mm,every node/.style={font=\sffamily\scriptsize,text=ink,inner sep=0.4mm}]
\node at (43,3.2) {\textbf{Held animal BA (\%)}};
\draw[pale] (16.0,0) -- (16.0,-37);
\node at (16.0,-39.6) {$ 30 $};
\draw[pale] (25.14999999999999,0) -- (25.14999999999999,-37);
\node at (25.14999999999999,-39.6) {$ 35 $};
\draw[pale] (34.3,0) -- (34.3,-37);
\node at (34.3,-39.6) {$ 40 $};
\draw[pale] (43.45,0) -- (43.45,-37);
\node at (43.45,-39.6) {$ 45 $};
\draw[pale] (52.599999999999994,0) -- (52.599999999999994,-37);
\node at (52.599999999999994,-39.6) {$ 50 $};
\draw[pale] (61.75,0) -- (61.75,-37);
\node at (61.75,-39.6) {$ 55 $};
\draw[pale] (70.9,0) -- (70.9,-37);
\node at (70.9,-39.6) {$ 60 $};
\node[anchor=east] at (14,-6) {\textbf{Fly}};
\draw[pale,line width=.33mm] (16,-3) -- (60.69043,-3);
\fill[ink] (60.69043,-3) circle (.69);
\draw[pale,line width=.33mm] (16,-6) -- (59.96392,-6);
\fill[rust] (59.12392,-6.84) rectangle (60.803920000000005,-5.16);
\draw[pale,line width=.33mm] (16,-9) -- (52.51033,-9);
\fill[sea] (52.51033,-7.96) -- (51.580330000000004,-9.75) -- (53.44033,-9.75) -- cycle;
\node[anchor=east] at (14,-18) {\textbf{Mouse}};
\draw[pale,line width=.33mm] (16,-15) -- (53.04469,-15);
\fill[ink] (53.04469,-15) circle (.69);
\draw[pale,line width=.33mm] (16,-18) -- (49.3975,-18);
\fill[rust] (48.5575,-18.84) rectangle (50.237500000000004,-17.16);
\draw[pale,line width=.33mm] (16,-21) -- (28.652620000000002,-21);
\fill[sea] (28.652620000000002,-19.96) -- (27.722620000000003,-21.75) -- (29.582620000000002,-21.75) -- cycle;
\node[anchor=east] at (14,-30) {\textbf{Worm}};
\draw[pale,line width=.33mm] (16,-27) -- (69.18163000000001,-27);
\fill[ink] (69.18163000000001,-27) circle (.69);
\draw[pale,line width=.33mm] (16,-30) -- (66.12003999999999,-30);
\fill[rust] (65.28003999999999,-30.84) rectangle (66.96003999999999,-29.16);
\draw[pale,line width=.33mm] (16,-33) -- (50.446090000000005,-33);
\fill[sea] (50.446090000000005,-31.96) -- (49.516090000000005,-33.75) -- (51.376090000000005,-33.75) -- cycle;
\node at (111,3.2) {\textbf{Human safeguard BA (\%)}};
\draw[pale] (84,0) -- (84,-37);
\node at (84,-39.6) {$ 20 $};
\draw[pale] (94,0) -- (94,-37);
\node at (94,-39.6) {$ 30 $};
\draw[pale] (104,0) -- (104,-37);
\node at (104,-39.6) {$ 40 $};
\draw[pale] (114,0) -- (114,-37);
\node at (114,-39.6) {$ 50 $};
\draw[pale] (124,0) -- (124,-37);
\node at (124,-39.6) {$ 60 $};
\draw[pale] (134,0) -- (134,-37);
\node at (134,-39.6) {$ 70 $};
\draw[pale,line width=.33mm] (84,-3) -- (91.686,-3);
\fill[ink] (91.686,-3) circle (.69);
\draw[pale,line width=.33mm] (84,-6) -- (133.767,-6);
\fill[rust] (132.927,-6.84) rectangle (134.607,-5.16);
\draw[pale,line width=.33mm] (84,-9) -- (133.151,-9);
\fill[sea] (133.151,-7.96) -- (132.221,-9.75) -- (134.08100000000002,-9.75) -- cycle;
\draw[pale,line width=.33mm] (84,-15) -- (94.562,-15);
\fill[ink] (94.562,-15) circle (.69);
\draw[pale,line width=.33mm] (84,-18) -- (133.13299999999998,-18);
\fill[rust] (132.29299999999998,-18.84) rectangle (133.97299999999998,-17.16);
\draw[pale,line width=.33mm] (84,-21) -- (133.119,-21);
\fill[sea] (133.119,-19.96) -- (132.189,-21.75) -- (134.049,-21.75) -- cycle;
\draw[pale,line width=.33mm] (84,-27) -- (101.146,-27);
\fill[ink] (101.146,-27) circle (.69);
\draw[pale,line width=.33mm] (84,-30) -- (134.191,-30);
\fill[rust] (133.351,-30.84) rectangle (135.031,-29.16);
\draw[pale,line width=.33mm] (84,-33) -- (133.189,-33);
\fill[sea] (133.189,-31.96) -- (132.259,-33.75) -- (134.119,-33.75) -- cycle;
\fill[ink] (36,-45) circle (.69);
\node[anchor=west] at (37.6,-45) {Ridge};
\fill[rust] (68.16,-45.84) rectangle (69.84,-44.16);
\node[anchor=west] at (70.6,-45) {Anchored};
\fill[sea] (102,-43.96) -- (101.07,-45.75) -- (102.93,-45.75) -- cycle;
\node[anchor=west] at (103.6,-45) {Sparse};
\end{tikzpicture}
\caption{Separate scGPT readout study. Animal balanced accuracy on withheld units and human balanced accuracy on the development safeguard for the same classifier. Horizontal scales differ. Each species has a separate fit. The unmodified human readout scored 70.83\% on the safeguard.}
\label{fig:retention}
\end{figure}

\begin{table}[htbp]
\centering\small
\caption{Animal fitting and held BA, human safeguard BA and held animal recall by age (\%). Refined starts at the dense edit. Sparse starts at the original readout.}
\label{tab:results}
\begin{tabular}{@{}llrrrrrr@{}}
\toprule
& & \multicolumn{2}{c}{Animal BA} & Human & \multicolumn{3}{c}{Held recall}\\
\cmidrule(lr){3-4}\cmidrule(l){6-8}
 & Method & Fit & Held & BA & Young & Middle & Old\\
\midrule
\plaininput tables/accuracies.tex
\bottomrule
\end{tabular}
\end{table}

\paragraph{Which ages are difficult to separate?}
We restricted the original three scores to two adjacent stages and evaluated cells from just those stages. For middle versus old worm, ridge and anchoring gave 70.17\% and 70.23\% BA. The larger difference occurred for young versus middle, at 69.09\% and 65.83\%. These comparisons cannot identify individual three-way error transitions. In fly, anchoring scores 71.63\% for young versus middle and only 57.78\% for middle versus old. Only the latter comparison excludes day 5, which comes from a different collection.

\paragraph{How much does composition matter?}
With prespecified weights for eight mouse tissue and cell-type combinations, 3,615 eligible cells gave 48.79\% BA for ridge, 45.74\% for anchoring and 35.82\% for sparse editing. Middle-stage recall was 41.98\% for ridge and 38.97\% for anchoring. Restriction changes both the eligible cells and the weights. It cannot separate tissue composition from sex, batch or age effects.

\paragraph{Performance on the source and recipient.}
The unedited human classifier scores 32.29\%, 32.77\% and 37.07\% on fly, mouse and worm. Every adaptation method improves these animal scores (Table~\ref{tab:results}). Using the animal ridge head for humans as well drops human BA from 70.83\% to 27.69--37.15\%. Anchored editing preserves 69.13--70.19\% on the human panel used to choose edits (Figure~\ref{fig:retention}). These scores measure compliance with a constraint evaluated repeatedly during selection. They do not establish performance on new donors.

\paragraph{Sparsity and fitting accuracy.}
Both dense alternatives change all 1,536 coefficients. Sparse editing changes an average of 144--168 depending on species and achieves lower held BA by 4.07, 11.34 and 8.56 points relative to anchoring. Sparse refinement of a dense edit raises fitting BA in every species. Held BA changes by $-0.02$, $-0.11$ and $+0.72$ points. In mouse, for example, the fitting score rises from 66.17\% to 68.42\% while held BA falls from 48.250\% to 48.145\% before rounding to two decimals.

\section{Dependence on the sampled animals}
\label{sec:robust}
For a collection-based assay, a natural concern is that a particular batch drives an apparent advantage. We performed a post hoc calculation on the locked unit scores. All fits and calls remain fixed. The calculation changes the weights of observed units within each stage, keeping each stage at one third. It differs from optimizing a worst-group training objective \citep{group}.

For comparator $m$, write $d_{au}$ for the anchored minus comparator recall in percentage points at unit $u$ of stage $a$. Let $D=\frac{1}{3}\sum_a\bar d_a$ be the ordinary BA contrast. Allow weights $p_{au}$ summing to one within each stage and satisfying
\[
 (1-\rho)/n_a \le p_{au} \le (1+\rho)/n_a,\quad 0\le\rho\le1.
\]
At $\rho=1$ any unit can receive up to twice its uniform weight.

\paragraph{Proposition 1.}
For the fixed table define
\[
 S=\frac{1}{3}\sum_{a=1}^3\frac{1}{n_a}\sum_{u\in U_a}
 |d_{au}-\operatorname{median}_{v\in U_a}d_{av}|.
\]
The exact range of BA contrasts is $[D-\rho S,D+\rho S]$. With unrestricted probability weights within each stage the endpoints are the averages of the three stage minima and maxima.

\begin{proof}
Set $p_{au}=(1+e_{au})/n_a$. Within each stage, $\sum_u e_{au}=0$ and $|e_{au}|\le\rho$. Subtracting a constant $c$ from every difference leaves the change in that stage mean unchanged. Its magnitude is at most $\rho\sum_u|d_{au}-c|/n_a$. For a median $c$, assign $+\rho$ above it and $-\rho$ below it. Neither strict side exceeds half the units, so entries at the median can absorb any imbalance. This attains the upper bound. Reversing signs gives the lower bound. Stages vary independently and convexity fills the interval. With unrestricted weights we can put all mass on an extremizing unit in each stage.
\end{proof}

\begin{table}[htbp]
\caption{Anchored minus comparator BA in percentage points. Ranges hold for the published unit contrasts rounded to 0.001 point. Weights vary within each age.}
\label{tab:bounds}
\centering\small
\begin{tabular}{@{}llrrrrr@{}}
\toprule
& & Equal & \multicolumn{2}{c}{Up to double} & \multicolumn{2}{c}{Unrestricted}\\
\cmidrule(lr){4-5}\cmidrule(l){6-7}
Species & vs. & weights & Min & Max & Min & Max \\
\midrule
\plaininput tables/ranges.tex
\bottomrule
\end{tabular}
\end{table}

\paragraph{A stable stage difference and a reversible ranking.}
Ridge remains ahead of anchoring under every within-stage mixture in fly and mouse (Table~\ref{tab:bounds}). For worm the contrast spans $-4.73$ to $+1.97$ points. Here $D=-1.673$ and $S=2.232$, so the upper endpoint reaches zero at $\rho\approx0.75$. Even while the overall ranking can reverse, every weighted average of the three middle-aged worm contrasts remains negative. The same middle-stage conclusion holds for fly and mouse. Anchoring also exceeds sparse editing in overall BA for every allowed mixture in every species. These are deterministic ranges on observed units. They give no probability of replication.

\paragraph{Dependence on ridge shrinkage.}
The ridge comparator also depends on its fitting rule. In 70 of 71 folds, fitting BA selects a penalty multiplier no larger than $10^{-3}$. For each fixed multiplier from $10^{-6}$ to $10^{-2}$, ridge remains ahead of anchoring on held BA in all species. At the strongest multiplier of 10 the ordering reverses in every species. We retain the original fold-specific selection throughout. The within-stage ranges apply to that selection alone.

\section{Discussion}

Pairing two measurements of a human cell gives a direct way to study the effect of a gene restriction. The map in Eq.~\eqref{eq:age} exactly matches two directions on the human features used to construct it. Downstream nonlinear layers, partial parameter changes and differences between species can all break that correspondence. An eligible classifier may therefore preserve human accuracy while failing to improve the animal task.

A study seeking to resolve intermediate ages should first establish that the classifier distinguishes the intervening stage reliably. In worm, the three-way average, the adjacent-stage comparisons and the collection-specific results lead to different judgments of how closely the readouts agree. Reporting all three exposes a loss of middle-stage recognition that is robust to the relative numbers of sampled collections.

\paragraph{How far can an edit move a decision?}
The human constraint motivates a testable explanation of stage-specific errors. At fixed feature length, directions with larger human feature second moments permit smaller corrections along the corresponding eigenvectors. For $\beta,\lambda>0$, let $B=H^\top M_HH+(\lambda/\beta)I$. The penalties in Eq.~\eqref{eq:obj} sum to $\beta\|\Delta B^{1/2}\|_F^2$. For a cell with column feature $x$ and distinct class indices $i,j$, the largest possible shift in the difference between their scores is
\[
\max_{\|\Delta B^{1/2}\|_F\le r}
|(e_i-e_j)^\top\Delta x|=r\sqrt{2x^\top B^{-1}x}.
\]
Indeed, the left-hand contrast is the Frobenius inner product of $\Delta B^{1/2}$ with $(e_i-e_j)(B^{-1/2}x)^\top$. Cauchy--Schwarz bounds its magnitude. Alignment at norm $r$ attains the bound when $x\ne0$, and both sides vanish otherwise. A larger initial deficit against a competing class cannot be overcome at this budget. This single-cell limit need not be attainable for several cells at once. Establishing whether middle-aged cells differ in their margins or allowable shifts requires new measurements.

\paragraph{When is a common classifier useful?}
The gene mapping already identifies species. An application can retain the human readout for human cells and use the fitted ridge classifier for each animal species. This gives the original 70.83\% human BA and the animal ridge scores by construction, at a cost of 1,539 extra scalars per species. The scientific purpose of sharing a readout is to test the compatibility of decision rules across a pair of domains. We find no accuracy advantage for deployment over that simple alternative.

\paragraph{How to test the interpretation.}
A direct replication should measure middle-stage recall on independently collected animals, using matched collection protocols across ages and explicit tissue and sex controls. A second comparison should vary regularization toward human coefficients and preservation of human scores independently, with matched intercepts and search budgets. Direct expression, untrained encoder and metadata baselines would help distinguish information about age from other sources of discrimination.

\section{Limitations and ethical considerations}

\paragraph{Sampling and bias.}
The 71 folds share units and the same animal cohorts recur across experiments. Fly age and collection differ together at day 5, only the middle mouse group includes females, and worm has three collections per stage. The human panels come from a single atlas. Differences in tissue composition, sex, cohort selection or batch can mimic age discrimination. Prior cohort use and repeated human safeguards preclude claims of independent validation. The supervised fits address one human--animal pair at a time. The human-only fits provide little evidence for a universal classifier.

\paragraph{Privacy, consent and access.}
We analyzed existing expression data. Some human donors may have contributed other cells to source training. Overlap with pretraining data also remains unresolved. We report aggregate scores and within-stage unit numbers and exclude cell and donor identifiers, expression records and model weights. The authors still need to verify the scope of consent and access for reuse, institutional review requirements for the human data and permissions for redistribution.

\paragraph{Potential misuse.}
The labels describe chronological groups in selected cohorts. A shared decision boundary cannot by itself identify conserved mechanisms of aging. These results provide no basis for estimating an individual's biological age, prescribing an intervention or inferring longevity.

\paragraph{Code and aggregate evidence.}
The \href{https://github.com/hongqin/scgpt-aging-wsp/tree/948cfb62d9d90aae154ffc98edd326e65b349ed2}{versioned research repository} contains the \artifact{docs/PARETO2.md}{two-model protocol}, \artifact{paper/pareto2_grid.csv}{aggregate grid}, \artifact{paper/pareto2_fallback.csv}{fallback counts and contributions} and \artifact{paper/unit_compare_tables.md}{scGPT unit summaries}. These files support the reported comparisons. Repeating model fitting requires separate access to the underlying inputs.

\section{Conclusion}
The usefulness of alignment for WSP depends on the human retention requirement. With strict retention, alignment expanded the set of folds in which Geneformer could accept an edit. At the primary limit every matched fit could edit, and alignment brought no consistent gain across models. A Pareto analysis should therefore report fallback rates alongside accuracy. The scGPT readout study adds a biological check. Even a small overall gap can conceal lower recall throughout an age group.

\section*{Acknowledgments and AI assistance}
OpenAI Codex assisted with experimental design, implementation, testing, computation, analysis and manuscript drafting. Numerical code produced all predictions. The work requires author review of the analyses, references and disclosure before submission.

\clearpage
\appendix
\section{Specification and verification of the two-model experiment}
\label{app:implementation}

\paragraph{The output solve.}
Fix the human-derived upstream edits of one method. Let $X$ be its feature matrix on the fitting rows and $H_s,H_n$ its features for shared and native human inputs. Append a column of ones to each matrix. The original output head $\Theta_0$ includes the bias as its last column. Write $M,M_s,M_n$ for diagonal weights with equal mass per stage, then unit and then cell within unit, and $\|V\|_M^2=\tr(V^\top M V)$. For the human-only search $X=H_s$. Let $P=I_3-\mathbf 1\mathbf 1^\top/3$ and $Y$ contain one-hot fitting labels. Define
\[
 R=(aY-X\Theta_0^\top)P,\qquad
 R_j=(Z_j^{\rm ref}-H_j\Theta_0^\top)P,\quad j\in\{s,n\}.
\]
Here $Z_s^{\rm ref}$ uses the fully folded output map on original shared features. $Z_n^{\rm ref}$ contains original native scores. This distinction matters because the upstream edits change $H_j$ before the output solve. We choose the correction $\Delta$ by minimizing
\[
 \|X\Delta^\top-R\|_M^2+
 \sum_{j\in\{s,n\}}\beta_j\|H_j\Delta^\top-R_j\|_{M_j}^2+
 \lambda\|\Delta\|_F^2 .
\]
With $C=X^\top M X$ and $G_j=H_j^\top M_jH_j$, the normal equations are
\[
 \Delta\left(C+\sum_j\beta_jG_j+\lambda I\right)
   =R^\top M X + \sum_j\beta_j R_j^\top M_j H_j.
\]
The matrix multiplying $\Delta$ is positive definite for $\lambda>0$. We evaluate $\Theta_0+t\Delta$ at $t\in\{0.5,1\}$, holding upstream changes fixed. Each $\beta_j$ independently takes values in $\{0.03,0.3,3\}$. We set $\lambda$ to $0.001$ or $0.1$ times the mean diagonal of $C$. The target amplitude is $a=q\sqrt{4.5}\,\sigma_s$ for $q\in\{0.5,2\}$, with $\sigma_s$ the weighted root mean square of the original class-centered shared human logits. The factor $\sqrt{4.5}$ normalizes a centered three-class one-hot row to unit root mean square.

\paragraph{Search budget.}
We evaluated three depths with seven references each (scaling, age alignment and five shuffled age assignments with seeds 201--205). Four more output references used identity, Procrustes or either of the two age directions alone. Across two models, the 25 families each had three A fits, one B fit and 71 C fits per model. The total was $2\times25\times75\times72=270{,}000$ guarded proposals plus $2\times75\times8=1{,}200$ ridge proposals. The six human limits reused the same proposals. The search compared objectives rounded to twelve decimals. The unmodified source always qualified.

\paragraph{Replay and separation.}
We captured the classification token after the final attention residual and normalization. Subsequent projections, residuals and classifier operations act separately on each position. We reconstructed them with their checkpoint-specific nonlinearities and normalization constants. The largest absolute unedited logit discrepancy against the earlier release was below $9\times10^{-6}$ in each model. All ordered class calls agreed. Human-only jobs used a file access guard, and a separate scoring process checked the frozen selections. The jobs shared a research account. Their separation was procedural.

Proposed weights used single precision with double-precision accumulation for the output layer and first-index ties. An independent reconstruction of the first and last fold in each species for both primary methods and both models reproduced the 24 selected heads and decisions. A recount recovered all 2,736 reported rows to printed precision. The \artifact{docs/PARETO2_VERIFICATION.md}{verification record} documents the checks and the timing of the post hoc analysis.

\section{What the scGPT readout penalty can protect}
\label{app:penalty}
Set $C=X^\top M X$, $G=H^\top M_H H$ and $A=C+\beta G+\lambda I$. For nonnegative cell weights, $\beta\ge0$ and $\lambda>0$, $v^\top A v\ge\lambda\|v\|^2$ for every $v$. Expanding Eq.~\eqref{eq:obj} gives a quadratic with variable terms
\[
 \tr(\Delta A\Delta^\top)-2\tr(\Delta X^\top M R).
\]
Completing the square gives a unique minimizer satisfying $\Delta A=R^\top M X$, which is Eq.~\eqref{eq:edit}. Because $R\mathbf 1=0$, the three rows of the correction sum to zero in exact arithmetic. It changes only class contrasts, and can have rank at most two even when every coefficient changes. This rank bound follows from the number of classes. A conventional three-class head can also be centered without affecting the argmax.

\paragraph{Score movement and recall.}
For human cell $i$, let $m_i$ be the gap between its largest original logit and its runner-up, and let $v_i$ be its three score changes. A change in winner requires $m_i\le\sqrt{2}\|v_i\|_2$, by Cauchy--Schwarz applied to a difference of coordinate vectors. Human cell weights $p_i=(M_H)_{ii}$ sum to one. For any $t>0$, the loss in human BA on this panel satisfies
\[
 \ba_{\rm before}-\ba_{\rm after}
 \le \sum_i p_i\,\mathbf 1\{m_i\le t\}
     +\frac{2}{t^2}\|H\Delta^\top\|_{M_H}^2.
\]
Indeed, the loss is at most the mass of changed winners. Outside the low-margin set, each changed winner contributes at least $t^2/2$ in squared movement before weighting. This bound can be vacuous if many cells have small margins. It explains why a quadratic penalty does not replace the empirical BA floor. It says nothing about other donors.

\section{Experimental specification for the separate scGPT readout study}
\label{app:unit}
\paragraph{Input checks.}
The human clock uses human-trained age weights on a pretrained scGPT backbone, with 12 blocks, 8 attention heads and hidden width 512. We retain the original vocabulary indices for 2,316 of 2,337 one-to-one ortholog mappings. Reference percentile ranks were computed from 221 donors, 9 fly groups, 23 mice and 12 worm collections, including intermediate ages where available. For $L$ units younger and $T$ tied among $N$ units, the percentile is $100(L+T/2)/N$. Eligibility intersects the fixed windows and existing labels. This is a cohort definition made before partitioning. It uses age metadata for the full development cohort.

We verified 17,106,565 expression values across all 61,885 eligible cells and nuclei. For mouse the input uses log1p of the counts per 10,000 in the archive's raw layer. Substituting the gene-scaled layer would change 7,586,306 of 7,869,780 bins. For worm, count normalization with or without log1p changed zero of 3,583,987 bins under the original tie draws. The within-cell order and ties are preserved in exact arithmetic by strictly increasing transformations. A gene-dependent scaling need not preserve them. The binning seeds were 101, 102, 103 and 104 for fly, worm, mouse and human. All animal batches contained one unit each, with at most 64 cells. Two frozen passes agreed exactly. We did not import previous edits.

\paragraph{Numerical grid.}
For both dense methods the eight multipliers are $10^k$, $k=-6,\ldots,1$. Ridge scales them by the mean diagonal of the centered target feature covariance. For the anchored readout they multiply $\tr(C)/512$. We cross these with $\beta\in\{0.1,1,10\}$, $q\in\{0.25,0.5,1,2,4,8,16\}$, $s\in\{0,0.5,0.9,1\}$ and $b$ equal to zero or one of the six signed $0.1q$ multiples of a centered one-hot vector. This gives 4,704 proposals. The norm limit is $\|\Delta\|_F\le8$. The solve uses float64, and each trial uses float32 coefficients. Among the first 16 eligible screen leaders, the best verified fitting BA wins, with grid order breaking ties.

\paragraph{Sparse schedule.}
The first 64 rounds use steps of size $\pm\{0.2,\allowbreak 0.1,\allowbreak 0.05,\allowbreak 0.025\}$ across the three output rows and 512 columns. The initial budget permits 128 changed entries and distance 3.2. This stage stops at the first stall. The next 128 rounds add $\pm\{0.0125,0.00625\}$ for single steps and use $\pm\{0.2,0.05\}$ for pairs. Two cyclic pairings per output row come from independent permutations drawn in sequence from a NumPy generator seeded by 6100 plus the zero-based round. The smaller absolute mean goes first. Each pair uses two distinct features with absolute mean above $10^{-8}$. The limits are 384 entries and distance 6. The refined arm uses this second schedule for 48 rounds with a seed offset of 128, distance 8 and unrestricted output support. Four consecutive stalls stop either continuation.

Each accepted edit must strictly increase fitting BA. If $r_0$ is an original age recall and $r$ its current value, its new value must be at least
$\min(r,\max(r_0,1/3)+0.002)$. A dense proposal starts at the source. A sparse round accepts the first verified eligible proposal among 16 screen leaders in descending fitting BA order. Screening allows a $10^{-5}$ tolerance. Final decisions use integer-weighted counts and the first index on ties. An empty eligible set retains the current head. All 71 folds had an eligible anchored candidate.

\paragraph{Execution and audit.}
One RTX PRO 6000 GPU ran two-pass capture in 148 seconds and fitting in 483 seconds, excluding startup. The fitting job evaluated or screened 320,830,168 proposal slots, including repeated or rejected sparse attempts. A CPU scoring job failed before prediction because its helper assumed all ages were present within a unit. A label-free feature calculation, verified on single-age fixtures, allowed the same locked panel to be scored in 21 seconds. Checks of fitting and safeguard scores found eight and three call differences, respectively, across 923 endpoint comparisons including repeated candidates. Maximum logit error was below $2.1\times10^{-5}$. All comparisons satisfied the preset limit of one call difference per cohort and endpoint. Held calls used float64. A second recount from ordered held logits recovered all 52 full and matched score rows within $10^{-12}$.

\paragraph{Reproducing the aggregate analysis.}
The \artifact{paper/conference/robustness.py}{aggregate calculations} and \artifact{paper/conference/figures.py}{figure code} check the digest of the aggregate table, verify the group counts and reconstruct the stage recalls from the per-unit rows. They reproduce the readout figures and numerical tables from the reported summaries. The held-unit contrasts are recorded separately before rounding, so the difference of two displayed scores may differ in the last decimal place from a displayed contrast. Tests independently enumerate discrete extremizers of the bounded reweighting problem for all three species. No access to the original model, cells or scheduler is needed for these calculations.

\begin{table}[htbp]
\centering\small
\caption{Binary BA between adjacent ages (Y young, M middle, O old) on withheld units. Changed output coefficients and Frobenius distance from the source are fold averages, excluding any bias.}
\begin{tabular}{llrrrr}
\toprule Species & Method & Y--M & M--O & Changed & Distance\\
\midrule
\plaininput tables/details.tex
\bottomrule
\end{tabular}
\end{table}

\begin{table}[htbp]
\centering\small
\caption{Ridge sensitivity. For each fixed multiplier, we show the number of fitting folds that selected it and its held BA over \emph{all} folds. These columns do not replace fold-local selection.}
\begin{tabular}{crrrrrr}
\toprule & \multicolumn{2}{c}{Fly} & \multicolumn{2}{c}{Mouse} & \multicolumn{2}{c}{Worm}\\
\cmidrule(lr){2-3}\cmidrule(lr){4-5}\cmidrule(lr){6-7}
Factor & Count & BA & Count & BA & Count & BA\\
\midrule
\plaininput tables/sensitivity.tex
\bottomrule
\end{tabular}
\end{table}

\paragraph{Mouse composition analysis.}
Each combination of tissue and cell type required at least ten cells per contributing mouse and two qualifying mice of each age. We averaged mice within each combination, then cell types within tissue and then the four tissues equally. All ten mice contributed to the retained subset. The weighted evaluation used the same held predictions as the full analysis.

\paragraph{Earlier development experiments.}
An earlier experiment used all eligible labeled animal cells to fit and report the same target endpoint (design A). The resulting BA scores were 64.42\%, 65.26\% and 66.84\%. A separate human-only search (design B) froze all heads before target scoring. Its combined model achieved 83.33\% human development BA and 31.00\%, 30.51\% and 33.32\% on fly, mouse and worm. Those experiments included other proposal families. Their scores should not be subtracted from the held scores to estimate an effect of the split. Table~\ref{tab:results} gives the paired fitting and held scores of the present protocol.

\section{Unit-level data for the sensitivity calculation}
\label{sec:units}
Table~\ref{tab:units} suffices to reproduce the bounds in Table~\ref{tab:bounds}. For each comparator, take the mean of the three within-age means. To compute $S$, take the absolute difference from the within-age median before averaging within and then across ages. Each unit contributes once, irrespective of the number of appearances. The printed differences have an absolute rounding error at most 0.0005 point. Any allowed weighted mean of these differences has at most the same error, as do its extrema, since the weights are nonnegative and sum to one.

\paragraph{Checking the middle-age comparison.}
Table~\ref{tab:stages} uses only the differences against ridge in Table~\ref{tab:units}. For each stage and species, average the differences over units. The last two columns give the smallest and largest middle-stage differences. A mixture with nonnegative weights summing to one can attain either endpoint, by giving the corresponding unit full weight. It cannot leave this interval.

For example, the three middle-aged worm differences in points are $-8.988$, $-10.739$ and $-10.884$. Their mean is $-10.204$ to three decimals. Even assigning all weight to the most favorable observed middle-aged collection leaves a deficit of $8.988$ points. By contrast, the age-specific maxima for young, middle and old collections give
\[
 (13.346-8.988+1.538)/3 \simeq 1.97
\]
points in overall BA. The positive upper endpoint therefore comes from gains at the two other stages. Interpreting that endpoint as good middle-age discrimination would reverse the message of the individual collections.

\paragraph{Scope of reproduction.}
The comparison uses paired differences recorded before the displayed scores were rounded. Subtracting two rounded recalls can change the result in the final decimal place. We use the paired column directly, with one row per unit rather than one per fold appearance. Neither this calculation nor the omission check below changes any classifier or its predictions.

\paragraph{Omitting one unit.}
A separate, prespecified sensitivity check recomputes the average after removing each single held unit in turn, with the remaining units of that age equally weighted. The ranges for anchored minus ridge were $[-0.44,-0.37]$, $[-2.45,-1.53]$ and $[-2.70,-0.60]$ points for fly, mouse and worm. For anchored minus sparse they were $[2.78,5.37]$, $[9.60,13.07]$ and $[7.49,9.83]$. These ranges explore only a small subset of the reweightings in Proposition~1.

\begin{table}[htbp]
\centering\small
\caption{Anchored minus comparator recall on withheld units, in percentage points. Unit numbers identify rows within stage and species only. Each appearance is a different fitting set that excludes the unit.}
\label{tab:units}
\begin{tabular}{llrrr}
\toprule Species & Unit & Folds & vs. ridge & vs. sparse\\
\midrule
\plaininput tables/paired.tex
\bottomrule
\end{tabular}
\end{table}


\clearpage
\begingroup
\small
\begin{thebibliography}{17}
\bibitem{wsp} R.~Takehi, J.~Teoh, A.~Zhang, and O.~Khattab.
\CiteLink{https://rikiyat.github.io/blog/weight-space-programming/}{Sparks of Weight-Space Programming}.
MIT CSAIL, research blog, 2026.
\bibitem{plato} V.~Cheng, J.~Liu, S.~H.~Sul, Y.~Baig, M.~Yau, and C.~R\'e.
\CiteLink{https://arxiv.org/abs/2612.33762}{Plato's Key: The Shared Geometry of Language Models}.
arXiv:2612.33762, 2026.
\bibitem{aman} M.~A.~U. Al Amin, K.~Le, and H.~Qin.
\CiteLink{https://doi.org/10.64898/2026.07.24.740647}{Single-cell foundation models identify shared and divergent transcriptomic signatures of aging across invertebrates and mammals}.
\emph{bioRxiv}, 2026. Preprint.
\bibitem{aida} K.~H.~Kock et al.
\CiteLink{https://doi.org/10.1016/j.cell.2025.02.017}{Asian diversity in human immune cells}.
\emph{Cell}, 2025.
\bibitem{fca} H.~Li et al.
\CiteLink{https://doi.org/10.1126/science.abk2432}{Fly Cell Atlas: A single-nucleus transcriptomic atlas of the adult fruit fly}.
\emph{Science}, 2022.
\bibitem{afca} T.-C.~Lu et al.
\CiteLink{https://doi.org/10.1126/science.adg0934}{Aging Fly Cell Atlas identifies exhaustive aging features at cellular resolution}.
\emph{Science}, 2023.
\bibitem{tms} Tabula Muris Consortium.
\CiteLink{https://doi.org/10.1038/s41586-020-2496-1}{A single-cell transcriptomic atlas characterizes ageing tissues in the mouse}.
\emph{Nature}, 2020.
\bibitem{gao} S.~M.~Gao et al.
\CiteLink{https://doi.org/10.1038/s43587-024-00631-1}{Aging atlas reveals cell-type-specific effects of pro-longevity strategies}.
\emph{Nature Aging}, 2024. \CiteLink{https://www.ncbi.nlm.nih.gov/geo/query/acc.cgi?acc=GSE229022}{GEO GSE229022}.
\bibitem{zimmerman} K.~D.~Zimmerman, M.~A.~Espeland, and C.~D.~Langefeld.
\CiteLink{https://doi.org/10.1038/s41467-021-21038-1}{A practical solution to pseudoreplication bias in single-cell studies}.
\emph{Nature Communications}, 2021.
\bibitem{cui} H.~Cui et al.
\CiteLink{https://doi.org/10.1038/s41592-024-02201-0}{scGPT: toward building a foundation model for single-cell multi-omics using generative AI}.
\emph{Nature Methods}, 2024.
\bibitem{geneformer} C.~V.~Theodoris et al.
\CiteLink{https://pubmed.ncbi.nlm.nih.gov/37258680/}{Transfer learning enables predictions in network biology}.
\emph{Nature}, 2023.
\bibitem{l2sp} X.~Li, Y.~Grandvalet, and F.~Davoine.
\CiteLink{https://proceedings.mlr.press/v80/li18a.html}{Explicit inductive bias for transfer learning with convolutional networks}.
\emph{ICML}, 2018.
\bibitem{lwf} Z.~Li and D.~Hoiem.
\CiteLink{https://arxiv.org/abs/1606.09282}{Learning without forgetting}.
\emph{ECCV}, 2016.
\bibitem{uce} R.~Gandikota, H.~Orgad, Y.~Belinkov, J.~Materzy\'nska, and D.~Bau.
\CiteLink{https://arxiv.org/abs/2308.14761}{Unified concept editing in diffusion models}.
\emph{WACV}, 2024.
\bibitem{saturn} Y.~Rosen et al.
\CiteLink{https://doi.org/10.1038/s41592-024-02191-z}{Toward universal cell embeddings: integrating single-cell RNA-seq datasets across species with SATURN}.
\emph{Nature Methods}, 2024.
\bibitem{zero} K.~K\k{e}dzierska, L.~Crawford, A.~Amini, and A.~Lu.
\CiteLink{https://doi.org/10.1186/s13059-025-03574-x}{Zero-shot evaluation reveals limitations of single-cell foundation models}.
\emph{Genome Biology}, 2025.
\bibitem{group} S.~Sagawa, P.~W.~Koh, T.~B.~Hashimoto, and P.~Liang.
\CiteLink{https://arxiv.org/abs/1911.08731}{Distributionally robust neural networks for group shifts: On the importance of regularization for worst-case generalization}.
\emph{ICLR}, 2020.
\end{thebibliography}
\endgroup
\end{document}